\RequirePackage{fix-cm}
\documentclass{article}
\usepackage[T1]{fontenc}
\usepackage{microtype,graphicx,booktabs,array}
\usepackage{preprint}
\usepackage{amsmath,amssymb,mathtools,amsthm}
\usepackage{tikz}
\definecolor{deep}{HTML}{125C70}
\definecolor{warm}{HTML}{A14A18}
\definecolor{mist}{HTML}{E7F2F4}
\definecolor{pale}{HTML}{FAEFE6}
\definecolor{grayline}{HTML}{9AA7AA}
\newtheorem{theorem}{Theorem}
\newcommand{\E}{\mathbb{E}}
\newcommand{\R}{\mathbb{R}}
\newcommand{\Bin}{\mathrm{Bin}}
\newcommand{\cL}{\mathcal{L}}
\newcommand{\sech}[1]{\par\noindent\textbf{#1}\enspace}
\newcommand{\titletext}{Credit Assignment When Rollouts Share a Prefix}
\usepackage[hyperfootnotes=false,colorlinks=true,allcolors=deep]{hyperref}
\title{\titletext}
\author{Hyunsung Lee}
\hypersetup{pdftitle={\titletext},pdfauthor={Hyunsung Lee}}

\begin{document}
\allowdisplaybreaks[2]
\maketitle

\begin{abstract}
Sharing a sampled prefix preserves each answer's distribution but can change the expected policy update. We study group relative policy optimization (GRPO) on trees whose shape is fixed before sampling. After group centering, a draw shared by $n$ of $G$ answers retains $(G-n)/(G-1)$ of its expected credit relative to independent sampling. If $n<G$, a scaled baseline comparison against the other $G-n$ answers restores the missing credit. On frozen Qwen3-14B, weighting two starts by path count or equally gives projected updates of $0.424$ and $0.584$ times the independent reference, close to $3/7$ and $4/7$. With standardized binary rewards, neither the per-draw nor the pooled correction guarantees a gradient once the group has four or more answers. We construct a joint objective that preserves standardized credit on every unshared token. In five paired Qwen3-8B-Base training runs, correcting centered credit increased prefix divergence at step 30 without establishing an accuracy gain.
\end{abstract}

\section{Introduction}

A model starts solving a problem in two ways. We finish the first solution six times and the second twice. Each of the eight answers has exactly the distribution it would have had if sampled from scratch. So what changes when we use them to train the model?

Consider a token in the first start. If a better choice raises the success probability of all six descendants, it also raises the average reward of the group. Subtracting this average from each reward removes six eighths of the signal for that token. With eight independent starts it would remove only one eighth. The token keeps just $2/7$ of the credit we expected.

The other start retains $6/7$. And a token sampled separately for each ending keeps its entire relative credit. A single training example now contains decisions with three different weights, even though we scored each answer in exactly the same way.

This matters for group relative policy optimization (GRPO; \citealp{shao2024deepseekmath}), which uses answers to the same problem to score one another. We separate two operations: \emph{centering} subtracts a mean; \emph{standardization} also divides by a measure of spread. Both use the same tree. Only one admits a general correction by counting descendants.

The basic tools are well understood. One can omit an action's descendants from a baseline \citep{schulman2015scg}. With independent binary rewards even the standardized update has an objective \citep{davis2025objective}. What happens when the baseline \emph{includes} descendants and the scale depends on their joint success?

\sech{What a correction can recover.}
The distinction turns on which parts of a comparison the sampled action can change. For centering, each outside answer supplies a valid comparison. For standardization, a shared decision can also change the scale applied to those outside answers. This leaves us with a choice: recover the expected reward gradient up to a constant, or keep the familiar standardized advantages on individual endings and identify the objective they permit.

We test the six-to-two prediction before optimization (Sections~\ref{sec:draws}--\ref{sec:frozen}), derive and test the count objective (Sections~\ref{sec:standard}--\ref{sec:count}), then follow the centered correction through training (Section~\ref{sec:training}).

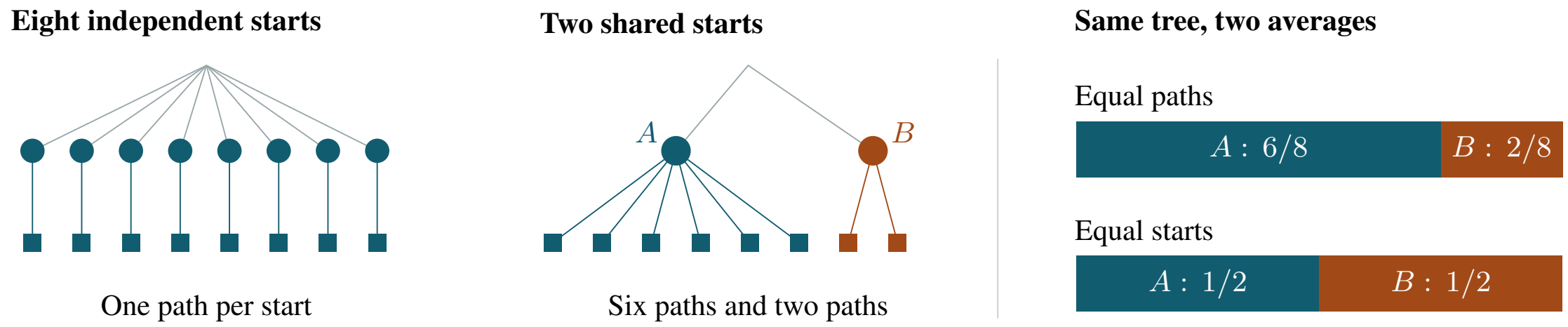
\begin{figure*}[t]
\centering
\begin{tikzpicture}[x=1pt,y=1pt,font=\small,draw=deep]
  \node[anchor=west,font=\small\bfseries] at (0,96) {Eight independent starts};
  \node[anchor=west,font=\small\bfseries] at (161,96) {Two shared starts};
  \node[anchor=west,font=\small\bfseries] at (324,96) {Same tree, two averages};
  \foreach \x in {0,...,7}{
    \draw[grayline] (63,83) -- (10+\x*15,57);
    \draw[deep] (10+\x*15,57) -- (10+\x*15,29);
    \fill[deep] (10+\x*15,57) circle(3.7);
    \fill[deep] (10+\x*15,29) ++(-2.7,-2.7) rectangle ++(5.4,5.4);
  }
  \draw[grayline] (206,57) -- (228,83) -- (266,57);
  \foreach \x in {0,...,5}{
    \draw[deep] (206,57) -- (168.5+\x*15,29);
    \fill[deep] (168.5+\x*15,29) ++(-2.7,-2.7) rectangle ++(5.4,5.4);
  }
  \foreach \x in {0,1}{
    \draw[warm] (266,57) -- (258.5+\x*15,29);
    \fill[warm] (258.5+\x*15,29) ++(-2.7,-2.7) rectangle ++(5.4,5.4);
  }
  \fill[deep] (206,57) circle(4.5);
  \fill[warm] (266,57) circle(4.5);
  \node[anchor=south east,text=deep] at(204,56) {$A$};
  \node[anchor=south west,text=warm] at(268,56) {$B$};
  \node at(63,9) {One path per start};
  \node at(228,9) {Six paths and two paths};
  \draw[grayline!55] (304,6) -- (304,85);
  \node[anchor=west] at(324,73) {Equal paths};
  \fill[deep] (328,49) rectangle (439,66);
  \fill[warm] (439,49) rectangle (476,66);
  \node[white] at (383.5,57.5) {$A:\,6/8$};
  \node[white] at (457.5,57.5) {$B:\,2/8$};
  \node[anchor=west] at (324,32) {Equal starts};
  \fill[deep] (328,8) rectangle (402,25);
  \fill[warm] (402,8) rectangle (476,25);
  \node[white] at (365,16.5) {$A:\,1/2$};
  \node[white] at (439,16.5) {$B:\,1/2$};
\end{tikzpicture}
\caption{\textbf{Count draws, then paths.} A circle is one sampled start; a square is one completed answer. In the middle tree, averaging over answers gives start $A$ three times as much weight as $B$ before centering. Averaging over starts gives them equal weight. The two conventions agree on a balanced tree.}
\label{fig:tree}
\end{figure*}

\section{What exactly is shared?}\label{sec:draws}

\sech{Draws, not strings.}
Fix a prompt. Its text carries no policy score. Each circle in Figure~\ref{fig:tree} represents a random choice. Reusing that choice makes its descendants dependent. Two independently sampled starts may happen to match. They still correspond to two draws, even if a system computes their common hidden states only once \citep{liu2025prefixgrouper}. Cancellation of credit on identical strings \citep{fontana2026hidden} is a property of the realized sample. We ask about the expectation over samples.

\sech{Sampling law.}
The tree has $G\ge 2$ leaves at equal depth. At each node $v$ we sample one action $a_v$ from policy $\pi_\theta$ given the preceding history $h_v$. Different children use independent randomness conditional on their history. A path $i$ receives a bounded reward $R_i$ depending only on that path. Every path has the law of one rollout. We write $J=\E[R]$ for its expected reward.

We assume smooth policies with fixed support, no direct dependence of rewards on parameters, and valid differentiation under the expectation. All nodes can use the same parameters. We can average over a fixed distribution of prompts.

\subsection{From paths to draws}

Write $s_v=\nabla_\theta\log\pi_\theta(a_v\mid h_v)$ for the score of a draw and $A_i$ for the weight, or advantage, of answer $i$. With equal weight per path the ascent update is
\begin{equation}\label{eq:path}
 \widehat g=\frac1G\sum_{i=1}^G A_i
     \sum_{v\in\mathrm{path}(i)} s_v .
\end{equation}
Here the $A_i$ are held fixed during differentiation. Our object is $F(\theta)=\E_\theta[\widehat g]$, before clipping, reuse of the batch or application of an optimizer.

Let $\cL_v$ be the set of leaves below $v$ and $n_v$ its size. We can visit each draw once instead:
\begin{equation}\label{eq:node}
 \widehat g=\sum_v \frac{n_v}{G}\,\bar A_v\,s_v,
 \qquad \bar A_v=\frac{1}{n_v}\sum_{i\in\cL_v} A_i .
\end{equation}
This is the frequency weighting used to reindex branch losses \citep{wang2026treetraining}; see also equations 1--5 of the preprint \citep{wang2025treetraining}. A mean advantage on a shared score must still be weighted by the number of copies it replaces.

\subsection{Which answers supply the baseline?}

We use one mean $\bar R=G^{-1}\sum_iR_i$ across \emph{all} leaves. For centering, $A_i=R_i-\bar R$, as in the fixed-length rule of \citet{liu2025drgrpo}. For binary standardization the same difference is multiplied by a common factor determined by the success count.

Other comparison groups answer different questions. Comparing siblings at a checkpoint \citep{he2026bpo,yang2025treerpo} asks which continuation is best \emph{given} a start. Normalizing averages across thought contexts \citep{wang2025grpoma} measures spread between starts. Neither uses the global spread across individual answers.

An implementation that repeats each descendant mean $n_v$ times has exactly the sum in \eqref{eq:node} before clipping \citep{cao2026treeadv}. This algebra does not cover adaptive selection of distinct children. Nor does choosing the branch weights before sampling \citep{lu2026optsttpo} decide which rewards should enter the baseline.

\sech{A simple check on the baseline.}
Suppose a start has $n$ descendants and their rewards have sum $T$. What multiplies its score? Omit the common division by $G$ and consider only centering. The distinction fits in three lines:
\begin{center}
\begin{tabular}{@{}ll@{}}
\toprule
Mean subtracted from each reward & Sum of credits\\
\midrule
All $G$ leaves & $T-n\bar R$\\
Only the $n$ descendants & $0$\\
Only outside leaves, $n<G$ & $T-n\frac{G\bar R-T}{G-n}$\\
\bottomrule
\end{tabular}
\end{center}
A local comparison can teach the model how to finish while saying nothing about how to start. If a method adds both a within-start and a between-start comparison \citep{ji2025treegrpo}, only the latter can survive summation on that start, provided the within-start contributions sum to zero. In contrast, a mean over visits that includes the current action \citep{wang2026rtmc} need not be a valid outside baseline.

\section{What centering takes away}\label{sec:center}

Consider a token sampled at depth $d$. In an independent rollout its contribution to the reward gradient is
\[
 g_d=\E[R\,\nabla_\theta\log\pi_\theta(a_d\mid h_d)] ,
 \qquad \nabla J=\sum_d g_d .
\]
Even independent answers lose a little credit when we center: each answer appears in its own baseline with weight $1/G$. Write $b=(G-1)/G$ for the retained fraction. We use $b\nabla J$ as the independent reference throughout the centering comparison.

\begin{theorem}[Credit retained by one draw]\label{th:center}
With centered rewards, the expected contribution of node $v$ at depth $d$ is
\begin{equation}\label{eq:retain}
 \underbrace{\frac{n_v}{G}\,b\,g_d}_{\text{independent reference}}
 \;\underbrace{\frac{G-n_v}{G-1}}_{\text{fraction retained}} .
\end{equation}
If $n_v<G$ for every draw, multiplying each contribution by
\begin{equation}\label{eq:nodefactor}
 K_v=\frac{G-1}{G-n_v}
\end{equation}
gives the expected update $b\nabla J$ on the entire tree.
\end{theorem}

\sech{Where the missing fraction goes.}
Imagine selecting another leaf uniformly from the $G-1$ alternatives to one path through $v$. Exactly $n_v-1$ of those leaves depend on the same draw. When comparing two such leaves, a change that benefits both disappears from their difference. The remaining $G-n_v$ comparisons are with leaves outside the subtree. Conditional on the history, none of those rewards responds to the action at $v$. This is why a count, with no estimate of reward correlations, determines the lost fraction.

\subsection{Why only outside leaves count}

Fix the prompt and the topology. The probability of the tree is the product of the conditional action probabilities, one factor per draw. Extra randomness in rewards, if any, must be independent of the action draws conditional on the relevant paths and have a parameter-independent law. We can include that randomness as auxiliary draws. Conditional on the history of $v$, the score has mean zero since the derivative of the total conditional probability is zero.

\begin{proof}[Proof of Theorem~\ref{th:center}]
For a leaf $i$ inside $\cL_v$, the path marginal and its depth-$d$ score have the single-rollout law, so $\E[R_i s_v]=g_d$. For an outside leaf, condition on $h_v$. The two paths have already diverged, and the outside continuation uses independent randomness. Thus
\[
 \E[R_i s_v]=\E\!\left[\E[R_i\mid h_v]\,\E[s_v\mid h_v]\right]=0
 \qquad (i\notin\cL_v).
\]
Independence without conditioning is unnecessary. In particular, the two paths may have many common ancestors. The baseline contributes $\E[\bar R s_v]=(n_v/G)g_d$. Each path through $v$ therefore contributes $(1-n_v/G)g_d$ before averaging. Summing and dividing by $G$ gives
\[
 \E\!\left[\frac{s_v}{G}\sum_{i\in\cL_v}(R_i-\bar R)\right]
 =\frac{n_v}{G}\left(1-\frac{n_v}{G}\right)g_d
 =\frac{n_v}{G}b\,\frac{G-n_v}{G-1}g_d .
\]
After multiplying by $K_v$, sum over the nodes at depth $d$. Their subtrees partition the $G$ paths, so their total is $b g_d$. Summing over depths gives $b\nabla J$ by the likelihood ratio identity for a single path. This is an equality of vectors even when the same parameter enters many nodes. Averaging over prompts preserves it.
\end{proof}

\sech{Two edge cases.}
On an unshared token $n_v=1$, so $K_v=1$. At the other extreme, a sampled stem common to \emph{every} answer has $n_v=G$. The sum of the centered advantages is then exactly zero on every batch. Multiplication cannot recover its credit. A fixed prompt, which has no sampled action, needs no correction.

\subsection{Leaving out a block of descendants}

Let $\bar R_{-v}$ be the mean outside $v$'s subtree. When $n_v<G$,
\begin{equation}\label{eq:loo}
 K_v\!\sum_{i\in\cL_v}(R_i-\bar R)
 = b\!\sum_{i\in\cL_v}(R_i-\bar R_{-v}).
\end{equation}

To see the equality on each sample, write $T_v=\sum_{i\in\cL_v}R_i$. Substituting $\bar R=(T_v+(G-n_v)\bar R_{-v})/G$ gives
\[
 T_v-n_v\bar R=\frac{G-n_v}{G}(T_v-n_v\bar R_{-v}).
\]

Each outside leaf enters the mean once, even if the other branches have different sizes. Dividing the corrected sum by $b$ recovers the usual leave-one-out rule for independent answers \citep{ahmadian2024rloo}. With shared draws the unit to leave out is a whole block. The validity of such a baseline follows from the stochastic computation graph rule of \citet{schulman2015scg}. Equation~\eqref{eq:loo} specifies its scale for the independent centered target.

\begin{figure}[ht]
\centering
\begin{minipage}{.98\linewidth}
\hrule
\smallskip
\textbf{Centered credit, one visit per draw}\par
\small\ttfamily
mean = sum(rewards) / G\\
for v in sampled\_nodes:\\
\hspace*{1em}n = leaves\_below[v]\\
\hspace*{1em}assert n < G\\
\hspace*{1em}c = reward\_sum[v] - n * mean\\
\hspace*{1em}c = c * (G - 1) / (G - n)\\
\hspace*{1em}loss -= c * logprob[v] / G
\smallskip
\hrule
\end{minipage}
\caption{Start the loss at zero and \emph{minimize} it. The credit already sums over descendants. A run of tokens with the same descendants can use their summed log probability.}
\end{figure}

\subsection{Which correction is forced?}

One can relax the assumption of identical marginal policies by assigning independent parameter blocks to all nodes. In that experiment use $\E[\bar R]$ as the objective. For the block $\theta_v$,
\[
 \partial_{\theta_v}\E[\bar R]=\frac1G\sum_{i\in\cL_v}\E[R_i s_v],
 \qquad
 \E[\widehat g_v]=\left(1-\frac{n_v}G\right)\partial_{\theta_v}\E[\bar R].
\]
The same outside argument applies, with no need to identify the inside expectations with each other. For each node choose a reward sensitive to that node's action, for example an indicator of a binary action with freely varying probability. The derivative need not vanish. For $n_v<G$, a fixed multiplier that recovers $b\,\partial_{\theta_v}\E[\bar R]$ for all such choices must therefore be $K_v$. This is necessity for a universal, node-by-node identity. With a common policy, cancellations across nodes may allow other aggregate corrections.

\subsection{One multiplier or one per draw?}

For a single fork let $n_1,\ldots,n_m$ be the numbers of endings from $m\ge2$ independent starts. The fraction retained by the whole prefix is
\begin{equation}\label{eq:pooled}
 r=\sum_{j=1}^m \frac{n_j}{G}\frac{G-n_j}{G-1}.
\end{equation}
This uses the same marginal policy at each start. A single \emph{pooled} multiplier $1/r$ repairs the aggregate in expectation. We reserve $K_v$ for the node correction, which repairs each contribution separately.

For $(6,2)$ the distinction between path and start weighting is visible without training a model:
\begin{align*}
 \text{Equal paths:}\quad
 &\tfrac68\cdot\tfrac27+\tfrac28\cdot\tfrac67=\tfrac37,\\
 \text{Equal starts:}\quad
 &\tfrac12\cdot\tfrac27+\tfrac12\cdot\tfrac67=\tfrac47 .
\end{align*}
Thus a pooled multiplier of $7/3$ is correct for equal paths but takes the equal-start expectation to $4/3$. The node factors are $7/2$ and $7/6$. Using a balanced split for this check would hide the error.

\sech{At several depths.}
Consider a three-step rollout that forks twice at each step. Eight leaves descend from two first draws and four second draws. The successive retained fractions are $4/7$, $6/7$ and $1$. A pooled multiplier for the first step would overcorrect the second. The local calculation is the same at both steps:
\begin{center}
\begin{tabular}{@{}lccc@{}}
\toprule
Draw & Leaves below & Retained & $K_v$\\
\midrule
First & 4 & $4/7$ & $7/4$\\
Second & 2 & $6/7$ & $7/6$\\
Third & 1 & $1$ & $1$\\
\bottomrule
\end{tabular}
\end{center}

\subsection{Prefix, suffix and parameter sharing}

For a single fork define $g_{\rm start}$ and $g_{\rm end}$ as the sums of the single-path $g_d$ over the respective positions. Under the common policy, the raw field is
\[
 F=a\,g_{\rm start}+b\,g_{\rm end},
 \qquad a=\sum_j\frac{n_j}{G}\left(1-\frac{n_j}{G}\right)=1-\sum_j\frac{n_j^2}{G^2}=br.
\]

With separate parameters for the prefix and suffix, $F=\mathrm{diag}(aI,bI)\nabla J$. With at least two starts both coefficients are positive. Hence $F^\top\nabla J>0$ away from critical points. If a single parameter affects both decisions, however, changing their relative weights can reverse the update.

\sech{A binary example.}
Let a start $Z\in\{0,1\}$ have probability $p$ of being one. An ending succeeds with probability $q$ after zero and $t$ after one. Then $J=(1-p)q+pt$. With $q$ fixed and $(p,t)$ free, the raw centered field is $F=(a(t-q),bp)$. Its mixed derivatives differ by $b-a$ even though the field points uphill.

Now let $\sigma(x)=1/(1+e^{-x})$ and tie both choices to one parameter $x$:
\[
 p(x)=\sigma(8x),\qquad q=\tfrac14,\qquad t(x)=\sigma(\log 3-48x/5).
\]
At $x=0$, $p=1/2$, $t=3/4$, $p'=2$ and $t'=-9/5$. The two contributions are $(t-q)p'=1$ and $pt'=-9/10$. For $(4,4)$ their coefficients are $1/2$ and $7/8$. This gives $J'=1/10$ but $F=-23/80$ and $FJ'=-23/800$. The node correction gives $bJ'=7/80$.

The two updates now point in opposite directions. No positive learning rate can reverse the raw update.

\sech{A penalty does not automatically scale with the update.}
Suppose the blocks are disjoint, the shape is fixed across prompts, and we subtract $\lambda\nabla P$ from the raw field. At a zero of this penalized field the prefix and suffix equations, after dividing the first block by $r$, are
\[
 b\nabla_{\rm start}J=\frac{\lambda}{r}\nabla_{\rm start}P,
 \qquad b\nabla_{\rm end}J=\lambda\nabla_{\rm end}P.
\]
For a separable penalty this corresponds to increasing the prefix penalty by $1/r$ relative to corrected centering. For a trajectory divergence $P=P_{\rm start}+\E_{Z\sim\mu_\theta}P_{\rm end}(Z)$ with prefix law $\mu_\theta$, the first block includes $\E[P_{\rm end}(Z)\nabla\log\mu_\theta(Z)]$. Rescaling the prefix-token penalty alone misses it. This observation concerns zeros of an expected field, not an adaptive optimizer or the divergence measured on fixed contexts. Analyses of regularized independent groups, such as \citet{mroueh2026rlvr}, concern a different sampling law.

For a direct test of the credit calculation we therefore hold the policy fixed. The unequal branches give us two different predictions on exactly the same sampled answers.

\section{Two averages on the same frozen rollouts}\label{sec:frozen}

The centering calculation makes two predictions for the same tree. We can distinguish them without taking an optimizer step. We freeze Qwen3-14B and measure the contribution of the first sampled token to the gradient on its output matrix. This is an audit of the sampling and aggregation convention. It tests one projection, not equality of full gradient vectors.

\subsection{A first-token measurement}
On each of the 500 problems in MATH-500 we sample one token for the start and 15 more per ending. We use the full softmax at temperature one for sampling and scoring. The reward is one if the automatic grader accepts the answer and zero otherwise.

The paired measurement uses Qwen3-14B in evaluation mode on NVIDIA B300 hardware. A chat prompt requests only the boxed final answer, with reasoning mode disabled. The prompt ends in the literal opening \texttt{\textbackslash boxed\{}. We grade the first completed box before an end marker. Let $h$ be the last hidden state at the supplied opening, $P$ the full vocabulary distribution and $e_z$ the coordinate vector of the first sampled token $z$. The log probability score with respect to the output matrix at this position is $(e_z-P)h^\top$. We measure this token's contribution only.

We generate 32 reference answers independently for each prompt. With $\bar R_{\rm ref}$ their mean reward, let
\[
 d=\frac1{32}\sum_{\ell=1}^{32}(R_\ell-\bar R_{\rm ref})e_{z_\ell},
 \qquad H(z)=\|h\|\,\frac{d_z-P^\top d}{\|d\|}.
\]
The probability term drops out of the reference gradient because its centered rewards sum to zero. The direction is therefore $dh^\top/\|dh^\top\|_F$, and $H(z)$ is the projection of the evaluated score. We set $H=0$ when the reference vanishes. This happened on 413 prompts. Only 87 directions are nonzero, but all 500 prompts remain in both means. Conditioning on the reference preserves linearity of the projection; constructing it from the tested answers would not justify the same argument.

\sech{Independent reference and evaluation streams.}
Write $S$ for the number of successes in the test group and $S_v$ for the number below start $v$.

On problem index $i$ starting from zero, the random seeds are $392617+2i$ for reference and $392618+2i$ for evaluation. Both streams use the full categorical distribution for all sampled positions. Each of 16 repetitions uses, in order, eight independent starts, $(4,4)$, $(6,2)$ and $(2,2,2,2)$. The 16 starts per repetition generate 32 evaluated paths. Including reference, each problem uses 288 first-token draws and 544 answers. For a start $v$ the uncorrected projected contribution is $H(z_v)(S_v-n_vS/8)/8$.

We first average repetitions within each problem. For each rule we divide the mean projection across problems by the mean for eight independent starts. This avoids dividing by a noisy or zero estimate on an individual problem. The independent denominator is $3.238$ with a 95\% interval of $[2.456,4.082]$. We resample problems jointly across rules 10,000 times (seed 12345), holding each problem's reference fixed and recomputing the ratio. The denominator stays positive throughout. The intervals are pointwise and do not adjust for multiple comparisons.

\subsection{The asymmetric split distinguishes the predictions}

\begin{table}[ht]
\centering
\caption{\textbf{Frozen Qwen3-14B on $(6,2)$.} Both averages use the same sampled starts and rewards. Intervals are pointwise 95\% bootstrap intervals over problems. The last two rows divide each start's contribution by its path weight before comparing with the independent mean.}
\label{tab:paired}
\small
\begin{tabular}{@{}lcc@{}}
\toprule
Centered credit & Target & Projection ratio\\
\midrule
Equal paths & $3/7$ & $0.424\ [0.383,0.465]$\\
Equal starts & $4/7$ & $0.584\ [0.526,0.644]$\\
Equal paths, pooled & $1$ & $0.990\ [0.894,1.085]$\\
Equal paths, $K_v$ & $1$ & $0.957\ [0.852,1.061]$\\
\midrule
Six-leaf start & $2/7$ & $0.264\ [0.229,0.300]$\\
Two-leaf start & $6/7$ & $0.904\ [0.802,1.011]$\\
\bottomrule
\end{tabular}
\end{table}

In Table~\ref{tab:paired}, each interval for the uncorrected averages contains its own prediction and excludes the other. The six-leaf start retains much less credit than the two-leaf start. Giving them equal weight therefore raises the aggregate. Both corrections bring the estimate close to one. The pooled row is a deterministic rescaling of the first row, not another replication.

\sech{Reconstructing the two averages.}
Let $x_6$ and $x_2$ denote the last two rows of Table~\ref{tab:paired}. Each measures projected credit per unit of path weight. The first two rows can be recovered from them:
\[
\begin{aligned}
 \tfrac68 x_6 + \tfrac28 x_2 &\simeq 0.424,\\
 \tfrac12 x_6 + \tfrac12 x_2 &\simeq 0.584.
\end{aligned}
\]
Averaging over starts transfers a quarter of the weight from the first start to the second. The resulting difference is $(x_2-x_6)/4$. It comes entirely from the reduction applied to the samples. The model has not changed.

\subsection{What the balanced controls cannot detect}
On $(4,4)$ and $(2,2,2,2)$, equal paths and equal starts give exactly the same update on every group. The pooled and node corrections also coincide. An implementation that silently averaged over starts would pass both checks.

Raw $(4,4)$ gives $0.540\,[0.482,0.596]$ against $4/7$; both corrections give $0.946\,[0.844,1.043]$. Raw $(2,2,2,2)$ gives $0.822\,[0.775,0.869]$ against $6/7$; both corrections give $0.960\,[0.905,1.014]$. All centered rules agree on every independent group. This is different from claiming each independent slot has exactly its expected contribution: one of eight individually normalized slot intervals misses one, $1.096\,[1.003,1.195]$.

Across all 32,000 groups we check two identities. Summing over paths agrees with counting each draw once with its descendant sum. The node correction agrees with the scaled outside baseline in \eqref{eq:loo}. The discrepancies are below $3\times10^{-14}$ in projected units.

\sech{What a projection can tell us.}
The comparison concerns one token after a supplied opening. It gives no estimate of the credit retained across a long reasoning trace. The many zero reference directions also limit what this projection can detect.

The centered comparison works because the effect of a shared draw on the baseline is linear. Dividing by the group standard deviation makes the weight of each comparison depend on the answers themselves. Does correcting the mean still recover a gradient?

\section{Why standardization is different}\label{sec:standard}

Now let each reward be zero or one. Write $S=\sum_i R_i$ for the number of successes. At $S=k$ the empirical variance is $u_k=k(G-k)/G^2$. Standardization uses
\begin{equation}\label{eq:standard}
 A_i=(R_i-S/G)W_S,\quad W_k=(u_k+\varepsilon)^{-1/2}
\end{equation}
with finite $\varepsilon\ge0$. Set $W_0=W_G=0$ since ties carry zero advantage. We also consider putting the stabilizer outside the square root, $W_k=1/(\sqrt{u_k}+\varepsilon)$, off ties.

With two or three leaves all mixed groups have the same spread. With four, one success gives variance $3/16$ and two give $1/4$. A draw can now change the weight on \emph{other} branches by changing the scale. Multiplying \eqref{eq:loo} by $W_S$ still gives an algebraic identity, but even the outside mean now comes with a factor that depends on the draw.

\subsection{A four-answer test for a gradient}

Return to the binary policy from Section~\ref{sec:center}. The starts $Z_j$ are independent with $\Pr(Z_j=1)=p$. Each ending succeeds independently given its start, with probability $q$ after zero and $t$ after one. All three probabilities lie strictly between zero and one. For fixed $q$ the policy has coordinates $(p,t)$, and $J=(1-p)q+pt$.

Write $F_p,F_t$ for the two expected update components. If $F$ is a gradient, the change in a scalar objective around a rectangle must sum to zero. For a small rectangle, the net change per unit area approaches the \emph{curl}
\[
 C=\partial_pF_t-\partial_t F_p .
\]
A nonzero value at even one interior point rules out a gradient on the full domain in these coordinates.

\begin{theorem}[The four-leaf boundary]\label{th:curl}
Take any single fork with at least two starts and at least one shared start. Under either standardization convention, multiply only the prefix credits by $K_v$ or by $1/r$. For $G\ge4$ the curl is not identically zero as a function of $(p,q,t)$. For $G\le3$ the corrected field is a constant multiple of $\nabla J$.
\end{theorem}

On $(2,2)$ both multipliers are $3/2$. At the point $(p,q,t)=(1/3,1/5,7/10)$ the 64 possible samples give
\[
 C=\tfrac7{20}(W_1-W_2)>0 .
\]
It is about $0.1083$ without a stabilizer. At $t=q$ this curl vanishes. The claim is about an identity, not a lower bound.

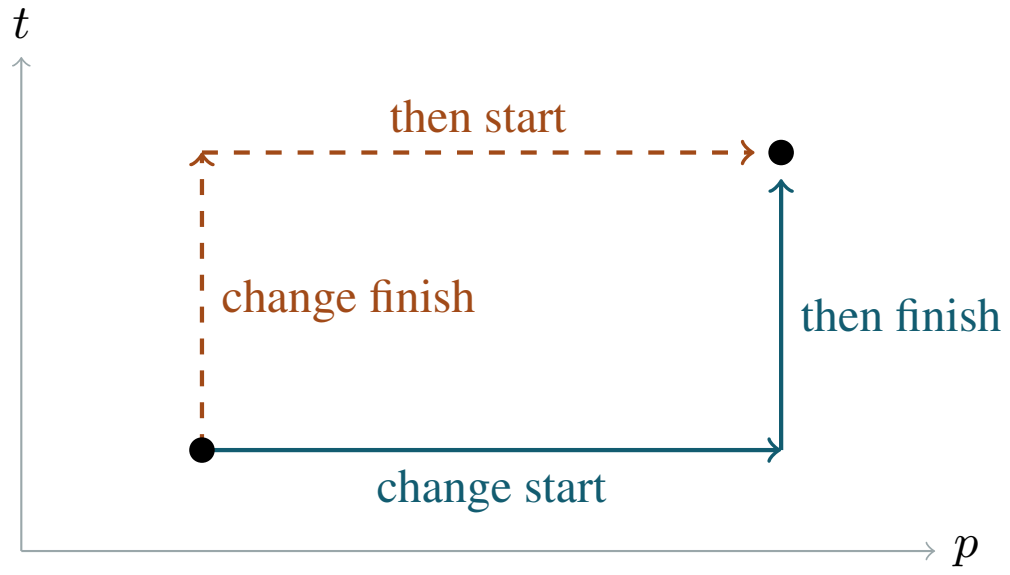
\begin{figure}[ht]
\centering
\begin{tikzpicture}[x=1pt,y=1pt,font=\small]
\draw[grayline,->] (18,12) -- (190,12) node[right,text=black] {$p$};
\draw[grayline,->] (18,12) -- (18,105) node[above,text=black] {$t$};
\draw[deep,thick,->] (52,31) -- (161,31) node[midway,below] {change start};
\draw[deep,thick,->] (161,31) -- (161,82) node[midway,right] {then finish};
\draw[warm,thick,dashed,->] (52,31) -- (52,87) node[midway,right] {change finish};
\draw[warm,thick,dashed,->] (52,87) -- (156,87) node[midway,above] {then start};
\fill (52,31) circle(2.4);
\fill (161,87) circle(2.4);
\end{tikzpicture}
\caption{\textbf{Two routes between the same policies.} Integrate the update along each route. A gradient gives equal totals. A nonzero curl measures the local discrepancy per unit area.}
\end{figure}

\sech{How the mismatch arises.}
Changing a start changes several success probabilities together. Changing just one ending affects the advantage of that ending through the number of successes among its peers. With a constant scale, the multiplier makes these effects agree in the two derivatives. With a random scale, the two derivatives weight one-success and two-success events differently. Their difference is proportional to $W_1-W_2$ on four leaves. The scale difference stays positive for finite stabilizers.

\subsection{Finite score formulas}

Let $Z_j$ denote the $j$th start and $X_j$ the number of successes below it. Given the starts, the $X_j$ are independent binomials of sizes $n_j$ with probabilities $q$ or $t$. Set $S=\sum_jX_j$ and $w_j$ equal to the chosen fixed prefix multiplier. Define
\[
 B_j=(X_j-n_j S/G)W_S,\qquad
 d(k)=\frac{(G-1-k)W_{k+1}+kW_k}{G}.
\]
The expected components in the coordinates $(p,t)$ can be evaluated without division by a probability:
\begin{align}
 F_p&=\frac1G\sum_j w_j\{\E[B_j\mid Z_j=1]-\E[B_j\mid Z_j=0]\},\label{eq:fp}\\
 F_t&=\frac pG\sum_j n_j\,\E[d(S-R_i)\mid Z_j=1],\qquad i\text{ any leaf below }j .\label{eq:ft}
\end{align}
Indeed the Bernoulli score reduces an expectation to the difference under the two possible outcomes of that trial. For the suffix trial, only $Z_j=1$ uses $t$. Conditional on all starts and the other endings, its advantage difference is exactly $d(S-R_i)$. These formulas are polynomials in the probabilities. Their boundary values below refer to polynomial continuation, not scores at zero probability.

\sech{Evaluating the four-leaf example.}
For $(2,2)$ set $w_j=3/2$ in \eqref{eq:fp}--\eqref{eq:ft}. Summing over the two starts and the four binary endings gives
\[
 C=(W_1-W_2)(t-q)(pq+3pt-2p-2q+1).
\]
At $(1/3,1/5,7/10)$ the last two factors multiply to $7/20$. At $t=q$ this curl vanishes; the other factor can vanish too. Theorem~\ref{th:curl} tests only the two specified corrections. It does not classify arbitrary tuples of weights.

\subsection{Proof of the four-leaf boundary}
The symmetric example illustrates the obstruction. To prove Theorem~\ref{th:curl} for every allowed split, we identify a coefficient of the curl whose sign does not depend on the split.

For $G=2,3$, all non-tied groups have the same $W_k$. Tied groups contribute zero under both rules. Theorem~\ref{th:center} and the formula for $a$ show that either correction gives $bW_1\nabla J$.

For $G\ge4$, write $\delta=W_1-W_2$. Since $u_2-u_1=(G-3)/G^2>0$, $\delta>0$ for either convention. Define shape constants
\[
 h=\sum_j n_j(n_j-1),\quad D=\sum_j n_j(G-n_j),\quad T=\sum_j n_j(n_j-1)(G-n_j).
\]
Each is positive under the sharing assumptions. We show that the coefficient of $t$ in $C(0,0,t)$ is positive.

\sech{Differentiate the prefix term.}
At $p=q=0$, only the conditioned start in \eqref{eq:fp} can produce successes. For $X\sim\Bin(n,t)$ the first two nonzero terms of the binomial sum give
\[
 \E[XW_X]=nt(1-t)^{n-1}W_1+2\binom n2 t^2(1-t)^{n-2}W_2+O(t^3)
 =nW_1t-n(n-1)\delta t^2+O(t^3).
\]
The second term is absent for $n=1$. Thus
\[
 \partial_t F_p(0,0,t)=\frac{1}{G^2}\sum_j w_j n_j(G-n_j)
 [W_1-2(n_j-1)\delta t]+O(t^2).
\]

\sech{Differentiate the ending term.}
The factor $p$ in \eqref{eq:ft} leaves a single active start after differentiation at zero. Its other $n_j-1$ endings have independent success probability $t$. Since $d(0)=bW_1$ and $d(1)-d(0)=-(G-2)\delta/G$,
\[
 \partial_p F_t(0,0,t)
 =\frac1G \sum_j n_j\,\E[d(\Bin(n_j-1,t))]
 = b W_1-\frac{(G-2)h}{G^2}\delta t + O(t^2).
\]
Here $d(\Bin(n_j-1,t))$ means $d$ evaluated on a variate with that law. Both corrections satisfy $\sum_j w_j n_j(G-n_j)=G(G-1)$. The constant terms cancel. The coefficient of $t$ in the difference is
\[
 \frac{\delta}{G^2}\left[2\sum_j w_j n_j(n_j-1)(G-n_j)-(G-2)h\right].
\]
For $w_j=(G-1)/(G-n_j)$ this equals $\delta h/G$. For $w_j=1/r=G(G-1)/D$, use
\begin{align*}
 2GT-Dh
 &=\sum_j n_j(G-n_j)\big[n_j(G-n_j)-(G-1)\big]\\
 &\quad+\sum_{j\ne \ell} n_j n_\ell(n_jn_\ell-1)\ \ge\ 0 .
\end{align*}
Expanding with $\sum_j n_j=G$ verifies the equality. Every term is nonnegative since $1\le n_j\le G-1$. Thus $2T/r\ge(G-1)h$ and the coefficient is at least $\delta h/G^2>0$. Continuity gives nonzero curl in the open cube. This proves the theorem. \hfill$\square$

A nonzero curl rules out a Euclidean gradient in these coordinates. It does not by itself rule out a more modest possibility: the expected update could still improve the same reward under a different choice of metric.

\section{When the corrected field still points uphill}\label{sec:dynamics}
For a single prompt, the start and ending probabilities can be adjusted separately. We first show why both corrected standardized rules then ascend the expected reward. We next tie parameters across prompts and construct a field with an attracting periodic orbit. This distinction separates a failure of the gradient identity from a failure of ascent itself.

\subsection{Ascent in the single-prompt coordinates}

The increments $d(k)$ are strictly positive, so $F_t>0$ by \eqref{eq:ft}. Similarly $F_q>0$ if $q$ is free. To sign $F_p$, hold the number $y$ of successes outside a start of size $n$ fixed. Set $a=(G-n)/G$, $s=x+y$, $u=s(G-s)/G^2$. Its summed advantage is $(as-y)W_s$. For $0<s<G$,
\[
 2au-(as-y)u'=\big[(G-n)s+y(G-2s)\big]/G^2>0.
\]
For $s>G/2$ use $y\le G-n$ to get the lower bound $(G-n)(G-s)/G^2$. The expression determining the sign of the derivative for the inside convention adds $2a\varepsilon$ to the left side; the outside convention adds $2a\varepsilon\sqrt u$. The endpoint limits for feasible ties are zero. Thus the advantage increases strictly with $x$. A common-uniform coupling of binomial trials shows that switching from probability $q$ to $t$ changes its expectation with the sign of $t-q$. Both multipliers are positive. This gives $F^\top\nabla J>0$ on the open cube. For $g=\nabla J$, the smooth symmetric matrix
\[
 M=\frac{gg^\top}{F^\top g}+I-\frac{FF^\top}{F^\top F}
\]
satisfies $MF=g$. Its two positive semidefinite terms have disjoint null spaces except at zero, so it is positive definite. The construction need not survive tying parameters across prompts.

\subsection{A counterexample with six prompts}
Consider the continuous dynamics $\dot\theta=F(\theta)$ on two shared parameters. Each of six equally likely prompts views the parameter plane rotated by a different multiple of $60^\circ$. Averaging cancels constant drift at the origin, but a rotational component survives. A shear lets us vary radial growth while keeping the rotational component fixed.

We give the full construction for the corrected standardized rule only. It uses two independent starts with two endings each, $q=1/4$, inside stabilizer $\varepsilon=33/1024$, and $w_1=w_2=3/2$. Thus $W_1=W_3=32/15$ and $W_2=32/17$. This is a static one-policy example. It requires neither a lagged policy \citep{ghosh2026predictable} nor a game with several players \citep{andrade2021learning}.

\sech{The policy and the local field.}

Use logits $x,y$ with $p=\sigma(x)$, $t=\sigma(y)$ and write $V=(p(1-p)F_p,t(1-t)F_t)$ for the update in these logits. Let $R_j$ rotate the plane by $j\pi/3$ for $0\le j<6$, and put
\[
 c=(0,\log 3)^\top,\qquad
 M_\lambda=\begin{pmatrix}1&\lambda\\0&1\end{pmatrix},\qquad
 H_\lambda(u)=M_\lambda^\top V(c+M_\lambda u).
\]
On prompt $j$ the logits are $c+M_\lambda R_j\theta$, for a shared $\theta\in\R^2$. The chain rule for the scores gives the mean update for equally likely prompts:
\[
 U_\lambda(\theta)=\frac16\sum_{j=0}^{5}R_j^\top H_\lambda(R_j\theta).
\]
In particular $U_\lambda(0)=0$. A rotation by $\pi/3$ permutes the six summands, making the field equivariant. A half-turn makes it odd.

To specify the calculation of the derivatives, for each ordered pair of binary starts $z$ and each vector of four binary rewards $a$, let $X_j$ count successes in pair $j$, $s=X_1+X_2$, $p_1=p$, $p_0=1-p$, $t_0=q$, $t_1=t$. Define
\[
 P(z,a)=\prod_{j=1}^2 p_{z_j}\,t_{z_j}^{X_j}(1-t_{z_j})^{2-X_j}.
\]
Direct score summation is
\[
 V=\frac14\sum_{z,a}P(z,a)W_s
 \begin{pmatrix}
 \frac32\sum_{j=1}^2(z_j-p)(X_j-s/2)\\
 \sum_{j:z_j=1}\sum_{i\text{ below }j}(a_i-s/4)(a_i-t)
 \end{pmatrix}.
\]
All 64 terms are polynomial in $p,t$. Differentiating at $c$ using $\sigma'=\sigma(1-\sigma)$ gives
\[
 D V(c)=
 \begin{pmatrix}
 0 &(9W_1+63W_2)/2048\\
 (45W_1+27W_2)/2048&-(15W_1+21W_2)/1024
 \end{pmatrix}.
\]

\subsection{Crossing and stability}

For $D=M_\lambda^\top D V(c) M_\lambda$, rotational averaging preserves the trace and the antisymmetric part while canceling the symmetric traceless part. The eigenvalues are $\alpha\pm i\omega$ where
\[
 \alpha=\tfrac12\operatorname{tr}D=\frac{189}{2720}\left(\lambda-\frac{95}{189}\right),
 \qquad \omega=\tfrac12(D_{21}-D_{12})=\frac{3}{1360}.
\]
Thus the eigenvalues cross the imaginary axis transversely at $\lambda_*={95}/{189}$.

Identify the plane with a complex coordinate $z$. A monomial $z^a\bar z^b$ can survive sixfold rotation only if $a-b\equiv1$ modulo six. Up to third order this leaves
\[
 \dot z=(\alpha+i\omega)z+\gamma z^2\bar z+O(|z|^5).
\]
There is no quadratic term. To compute $\beta=\Re\gamma$ at the crossing, let $Q(u)$ be the coefficient of $h^3$ in $u^\top H_{\lambda_*}(hu)$. This is a homogeneous quartic. Its angular mean equals that of its sixfold average, which on the unit circle is $\beta$. The circle averages of the fourth and mixed second powers are $3/8$ and $1/8$ respectively.

Substitute the two logistic series into the displayed sum for $V$. For a logit with initial probability $v$ and slope $l$ the coefficients of orders one through three are $v(1-v)$ times
\[
 l,\qquad l^2(1-2v)/2,\qquad l^3(1-6v+6v^2)/6 .
\]
With slopes $u_1+\lambda_* u_2,u_2$ the four values in the order $(1,0),(0,1),(1,1),(1,-1)$ are
\[
 (Q_1,Q_2,Q_3,Q_4)=
 \left(0,\frac{245203409}{29381522688},
 -\frac{20992977619}{293815226880},\frac{5915004167}{293815226880}\right).
\]
Consequently
\[
 \beta=\frac{4(Q_1+Q_2)+Q_3+Q_4}{16}
       =-\frac{439153091}{391753635840}<0 .
\]
The planar Hopf theorem applies: the field is analytic, the frequency is nonzero, the crossing slope is positive, and the cubic radial coefficient at the crossing is negative. For sufficiently small $\lambda-\lambda_*>0$ there is an attracting periodic orbit. Equivalently, after writing the radius as $\sqrt{\lambda-\lambda_*}\,r$, the leading return displacement per turn is $(\lambda-\lambda_*)(2\pi/\omega)r(189/2720+\beta r^2)$. Its positive root is simple with negative derivative, hence persists as an attracting fixed point of the return map. This does not specify a large interval of shears or an orbit of a discrete optimizer.

If $U_\lambda=M^{-1}\nabla\Phi$ for a smooth positive definite metric, then along the orbit $\dot\Phi=U_\lambda^\top M U_\lambda>0$, contradicting return to the initial point. This argument concerns this particular tied field. On the same prompts corrected centering is a gradient by Theorem~\ref{th:center}.

This orbit is a property of a deliberately constructed mixture. It makes no prediction of cycling in language model training. It motivates a constructive question: can we change the credit of shared draws so that a scalar objective exists, without changing the advantages on unshared tokens?

\section{A count objective that keeps unshared credit}\label{sec:count}

The ending derivative in \eqref{eq:ft} suggests how to construct the objective. With $k$ successful peers, flipping one reward from failure to success changes its own advantage from $-kW_k/G$ to $(G-1-k)W_{k+1}/G$. Their difference is exactly $d(k)$. We can therefore build an objective one success at a time.

Define $L(0)=0$ and, for $0\le k<G$, set
\begin{equation}\label{eq:L}
 L(k+1)-L(k)=\frac{(G-1-k)W_{k+1}+kW_k}{G}.
\end{equation}
Now interpret a shared draw as contributing a \emph{block} of successes. If $S_v$ successes come from below $v$, the rest of the tree has $S-S_v$ successes. Give the draw the change in value from the outside count $S-S_v$ to the total $S$.

\begin{theorem}[A joint objective]\label{th:count}
On any fixed tree with binary rewards, including a common stem, give each draw the single credit
\[
 c_v=\begin{cases}
 A_i & n_v=1,\quad \cL_v=\{i\},\\
 L(S)-L(S-S_v) & n_v>1 .
 \end{cases}
\]
With arbitrary sharing of policy parameters,
\[
 \E\!\left[\frac1G\sum_v c_v s_v\right]
 =\nabla_\theta \E_\theta[L(S)/G].
\]
\end{theorem}

This keeps $A_i$ on \emph{every} token of an unshared ending, including nonfinal tokens. The count difference is used once per shared draw. Multiplying it again by the number of descendants would double count them.

\begin{proof}[Proof of Theorem~\ref{th:count}]
The tree likelihood has score $\sum_v s_v$. As $L$ is fixed independently of the policy parameters,
\[
 \nabla \E[L(S)/G]=\frac1G\sum_v\E[L(S)s_v].
\]
The joint vector of outside rewards is conditionally independent of the action at $v$ given $h_v$. Thus \emph{any} function of $S-S_v$ is an admissible baseline. Subtracting $L(S-S_v)$ proves the shared-node formula, including a common stem for which this baseline is $L(0)=0$.

If $n_v=1$, let $i$ be the only descendant and $k=S-R_i$. Its two possible advantages are $A(0,k)=-kW_k/G$ and $A(1,k)=(G-1-k)W_{k+1}/G$. By definition,
\[
 L(k+1)-A(1,k)=L(k)-A(0,k).
\]
Whatever the remaining tokens on path $i$, the difference $L(S)-A_i$ depends only on $k$. It is an admissible baseline for every draw with only this descendant. This proves the formula for all such tokens without making a terminal-action assumption.
\end{proof}

\sech{A worked group.}
Take $(2,2)$ and no stabilizer. Suppose the first start succeeds twice and the second fails twice. The standardized advantages are $+1,+1,-1,-1$. The pooled correction credits the starts with $+3$ and $-3$ before the common division by four. The count rule assigns $L(2)$ and zero instead: the second start added no successes to the other two. Both rules still attach $+1$ or $-1$ to each unshared token. The distinction lies entirely in what the shared decisions learn.

\subsection{Two baselines for the same objective}

Another version, which we call Count with leave-out scaling, replaces the shared credit when $1<n_v<G$ by
\begin{equation}\label{eq:outside}
 L(S)-\frac{G}{G-n_v} L(S-S_v).
\end{equation}

Since $G/(G-n_v)$ is fixed by the tree, the subtracted term is still a function of outside rewards. The target is unchanged, although the two estimators can have different variances.

\sech{Computing the update.}
Tabulate $L$ once for the group size and stabilizer. In one pass from the leaves to the prompt, add child counts and successes. A second pass assigns $c_v$. For gradient ascent, differentiate
\[
 \frac1G\sum_v c_v\log\pi_\theta(a_v\mid h_v)
\]
with credits held fixed. Negate this expression for a loss to minimize. Apart from scoring actions, the work is linear in the number of sampled nodes. Each draw stores two integers. A run of tokens with the same descendants can reuse one credit.

\subsection{What the leaf credit determines}

Let each final reward be an independent Bernoulli trial conditional on its history, with a freely varying success probability $v_i$ independent of all earlier parameters. This subfamily suffices to test a purported universal rule. If the final score uses $A_i$, the $v_i$ component of the expected update is $\E[d(S-R_i)]/G$, since other draws do not use $v_i$. Any potential must therefore coincide with $\E[L(S)/G]$ up to a term independent of all $v_i$ on their connected open cube. Earlier parameters may still enter that term. This is not uniqueness of every internal-node estimator.

A fixed multiple of expected mean reward would have constant derivative in each $v_i$. Letting the other probabilities approach deterministic outcomes isolates each $d(k)$ by continuity. But
\[
 d(0)-d(1)=\frac{G-2}{G}(W_1-W_2)>0\quad(G\ge4).
\]
Changing only the credit of shared draws therefore cannot recover a fixed multiple of the mean reward gradient for every policy. Conversely, with constant unit weights off ties, $d(k)=b$, $L(S)=bS$, and \eqref{eq:outside} gives $b[S_v-n_v(S-S_v)/(G-n_v)]$, identical to \eqref{eq:loo}. The unscaled count difference gives $bS_v$ instead and agrees only after multiplying by the score and averaging.

\subsection{What does this objective value?}

With four answers and no stabilizer the first success adds $\sqrt{3}$ to $L$ and the second adds $1+1/\sqrt{3}$. A policy that produces four successes together or none at all can have the same mean reward as one that produces independent successes, yet receive a different expected count value.

At $G=4$, put $e(s)=L(s)-sL(4)/4$. Symmetry $W_k=W_{4-k}$ gives
\[
 (e(0),e(1),e(2),e(3),e(4))=(0,(W_1-W_2)/4,0,-(W_1-W_2)/4,0).
\]
Let one group have four independent trials of success probability $1/4$, and another group copy one Bernoulli outcome four times. Both have $\E S=1$. The second has $e(S)=0$ always. In the first, $\Pr(S=1)-\Pr(S=3)=3/8$, giving an expected objective difference $3(W_1-W_2)/128$. The second group is realized by a common start with deterministic endings. The strict gap persists by continuity with sufficiently small noise in those endings.

\sech{What is specific to sharing?}
With independent binary answers, $S$ is binomial and the expected count objective is a scalar function of the single success probability \citep{davis2025objective}. The same reduction need not hold under sharing. This is one way advantage shaping changes the effective reward \citep{thrampoulidis2025advantage}. Here even the law of the arguments of that reward changes.

Other obstructions to an objective arise with inconsistent discounting \citep{nota2020policy}, more than two reward levels \citep{patel2026odrpo} or rewards that depend on opponents in the group \citep{gao2026tournament}. None is required here. Each answer has a binary grade of its own.

\subsection{A paired check on the frozen model}\label{sec:counts}

We reuse the one-token measurements of Section~\ref{sec:frozen} for an exploratory comparison of \emph{standardized} credit. This is a reanalysis of the same frozen draws, not a new model run. We use the inside convention with $\varepsilon=10^{-4}$, as in the 8B training comparison. For each group we estimate the prefix part of the gradient of the joint objective directly by
\[
 D=\frac{L(S)}8\sum_{v\text{ a start}} H(z_v).
\]
This likelihood ratio estimate counts each shared draw once. We compute $C_0$ using the shared credit in Theorem~\ref{th:count} and $C_1$ using \eqref{eq:outside}. They target the same expectation as $D$. For comparison let $N$ use standardized advantages with $K_v$, and $P_{\rm pool}$ use standardized advantages with $1/r$. These are projections in score units with no independent denominator. In particular the centering predictions $3/7$ and $4/7$ are not targets for these quantities.

\par\medskip\noindent\begin{minipage}{\linewidth}
\centering\small
\captionsetup{hypcap=false}\captionof{table}{\textbf{Projected standardized updates on frozen Qwen3-14B.} Upper panel: means. Lower panel: paired differences with pointwise 95\% prompt bootstrap intervals using the same 10,000 resamples as the centering check.}
\label{tab:countcheck}
\begin{tabular}{@{}lrrrrr@{}}
\toprule
Shape & Direct $D$ & Count $C_0$ & Scaled $C_1$ & Node $N$ & Pooled $P_{\rm pool}$\\
\midrule
$(2,2,2,2)$ & 7.781 & 7.474 & 7.371 & 6.889 & 6.889\\
$(4,4)$ & 6.939 & 7.131 & 7.323 & 6.232 & 6.232\\
$(6,2)$ & 7.385 & 7.216 & 7.527 & 7.227 & 7.466\\
\bottomrule
\end{tabular}

\medskip
\begin{tabular}{@{}lccc@{}}
\toprule
Shape & $C_0-D$ & $N-C_0$ & $N-C_1$\\
\midrule
$(2,2,2,2)$ & $-0.308\,[-1.275,0.657]$ & $-0.585\,[-0.953,-0.228]$ & $-0.482\,[-0.645,-0.333]$\\
$(4,4)$ & $0.192\,[-0.545,0.949]$ & $-0.899\,[-1.558,-0.271]$ & $-1.091\,[-1.448,-0.774]$\\
$(6,2)$ & $-0.169\,[-0.961,0.661]$ & $0.010\,[-0.890,1.002]$ & $-0.301\,[-0.508,-0.114]$\\
\bottomrule
\end{tabular}
\end{minipage}\par\medskip

Table~\ref{tab:countcheck} compares these estimators on each of the three shared shapes. The direct estimator is noisy. All three $C_0-D$ intervals contain zero; so do all three $N-D$ intervals. Against the two count baselines, $N$ is lower on the balanced shapes. On $(6,2)$ only the comparison with $C_1$ excludes zero, and the pooled contrast $P_{\rm pool}-C_1$ is $-0.061\,[-0.431,0.291]$. \par\smallskip
\sech{Why the baseline matters.}
The baselines change the variance of paired differences as well as of individual estimators. For example, on $(6,2)$ the mean within-problem sample variance over the 16 repetitions is 887 for $C_0$, 1434 for $C_1$ and 1148 for $N$ (rounded to integers). Common randomness can make a difference precise despite large marginal variances. These comparisons test one objective in one direction. A difference from that objective is neither a measurement of curl nor evidence against every other possible objective.

\section{Policy movement and accuracy during training}\label{sec:training}
The frozen measurements isolate credit assignment at one policy. Once we update the parameters, two rules that start from the same samples can generate different answers on the next batch. We compare the resulting policies at a fixed number of steps and at a fixed divergence target. The count estimators in Section~\ref{sec:counts} were evaluated on frozen draws only; the standardized training arm uses a pooled multiplier.

\subsection{A comparison with paired seeds}

We train Qwen3-8B-Base on math problems by low-rank adaptation (LoRA), using five matched seeds. Each step samples six problems with eight answers each. The independent arm uses centered rewards. The three $(6,2)$ arms use centering, centering with $K_v$, and standardization with the pooled multiplier. They share the first 128 token slots and generate 384 more slots per path. We take two epochs of clipped policy updates on each batch. The three tree arms receive identical first batches within each seed; subsequent samples depend on the updated policies.

The training hardware is NVIDIA B300. We use the training split of MATH-lighteval, requiring a boxed gold solution. Of 7,500 training examples, two lack a boxed answer. No training question matches a MATH-500 question after whitespace normalization. We exclude 142 training prompts longer than 384 tokens and reserve 16 problems after shuffling with seed 1389. This leaves 7,340 training problems. The prompt requests a concise step-by-step solution with a boxed final answer. Each seed shuffles the pool once; the first 180 questions give the 30 batches. The four arms share the order and adapter initialization within each seed (42, 123, 777, 1001 and 1002).

\sech{Sampling.}
Model computations use the 16-bit \texttt{bfloat16} format. We sample at temperature one without truncating the vocabulary. For step $j$ starting at one and run seed $s$, the generation seed is $100000s+j$. Tree batches broadcast the first and seventh rows of each eight-answer group to rows one through six and seven through eight, respectively, for the first 128 generated positions. All paths then sample their own endings. Each row runs to 512 slots. We retain tokens through and including the first end marker, ignoring later tokens in grading and optimization. An automatic grader checks the extracted answer against the gold solution. The reduced-precision decoder is approximate: in the recorded validation batches its most probable token agreed with teacher forcing at 98.80--99.29\% of valid positions.

\sech{What is held fixed?}
The decoder keeps a separate row for every path and broadcasts the sampled starts. Each arm processes 737,280 answer slots over 30 steps. This design holds the number of decoder slots fixed, including repeated prefix work. It tests the effect of coupling the draws, not a speedup from caching. If one computed each distinct prefix only once, the slot count per problem would change from $8(128+384)=4096$ to $2(128)+8(384)=3328$. The difference of $18.75\%$ is a counting calculation, not measured time saved.

\sech{Which tokens count?}
Across five seeds each arm has $3{,}686{,}400$ slots. Matching slots does not match the number of tokens contributing to the loss.

The valid training token totals across the five seeds are $2{,}228{,}118$, $2{,}253{,}665$, $2{,}324{,}309$ and $2{,}212{,}219$, in Table~\ref{tab:train} order. These counts use the same end-marker mask as the loss.

\subsection{The update applied to each batch}

We train rank-32 adapters with scale parameter 64 in the query, key, value, attention output, gate, up and down projections. The Adam optimizer with decoupled weight decay (AdamW) uses learning rate $3\times10^{-4}$, moment parameters $(0.9,0.999)$, numerical constant $10^{-8}$, zero weight decay and gradient norm clipping at one. Each of two epochs uses one update accumulated over microbatches of eight paths. For valid token $j$, denote the group advantage including its position multiplier by $A_j$, the current log probability by $\ell_j$, and the detached, teacher-forced log probabilities under the pre-update and base policies by $\ell_j^{\rm old},\ell_j^0$. Put
\[
 r_j=\exp(\operatorname{clip}(\ell_j-\ell_j^{\rm old},-20,20)),
 \qquad b_j=\operatorname{clip}(\ell_j^0-\ell_j,-20,10).
\]
For the set $V$ of valid positions the minimized loss is
\[
 -\frac{\sum_{j\in V}\min\{r_jA_j,\operatorname{clip}(r_j,0.8,1.2)A_j\}}{48\cdot512}
 +\frac{0.02}{|V|}\sum_{j\in V}(\exp(b_j)-1-b_j).
\]
Only the first 128 positions get the multiplier $7/2$ or $7/6$ for corrected centering, or $7/3$ for standardization with the inside stabilizer $10^{-4}$. Raw centering and independent sampling use unit multipliers. The sampled penalty in this loss is distinct from the evaluation divergence.

\subsection{Measuring movement and choosing checkpoints}
We measure movement by the Kullback--Leibler (KL) divergence from the current policy to the base policy on a fixed panel of training-side contexts. We report the prefix and suffix separately because both use the same parameters.

Using seed 1945, we generate one fixed base continuation for each of the 16 reserved questions. On these contexts we compute the full categorical divergence from current to base at each valid position. The prefix includes 1,983 valid positions and the suffix 2,883. Hence
\[
 D_{\rm all}=\frac{1983D_{\rm prefix}+2883D_{\rm suffix}}{4866}.
\]
Using the nominal 128 and 384 slots as weights would ignore early stopping. At step 30 the total means are $0.0653$ (independent), $0.0630$ (centered), $0.0754$ (centered with $K_v$) and $0.1468$ (standardized with pooled correction). These are conditional divergences on fixed contexts, not full trajectory divergences.

\sech{Displacement targets.}
The controller accepts the proposed update unless it overshoots the next total target ($0.05,0.10,0.15$ in order) by more than $0.001$. On such an overshoot, we bisect the line segment from the pre-update to the proposed parameters up to 12 times, aiming for error at most $0.001$, retaining the closest trial if needed. We record a hit within $0.002$. In Table~\ref{tab:train} order, the controller shortened 3, 1, 1 and 8 of 150 batch steps per arm. The guard above $0.20$ after the last target never fired. The first target was reached in 4, 5, 5 and 5 seeds. Only the standardized arm reached the second and third targets (5 and 3 seeds). We use the recorded checkpoints without interpolating accuracy.

\sech{Evaluation and pairing.}
The fixed panel guides the controller, so its divergence is not a held-out performance measure. At each hit and at step 30 we evaluate on all 500 MATH-500 test questions. For each problem we grade one greedy answer and one answer sampled at temperature $0.7$ with fixed batch seeds 9999 and 10249. We report automatic grades, which may reject equivalent expressions. Evaluations at successive checkpoints are dependent. For each contrast we subtract raw centering from corrected centering within seed, then average the five differences. Percentile intervals use 10,000 resamples of seed pairs (seed 4242).

\subsection{After 30 steps}
\begin{figure*}[t]
\centering
\begin{tikzpicture}[x=1pt,y=1pt,font=\small]
\node[anchor=east,font=\small\bfseries] at(29,139) {Seed};
\node[anchor=east] at(29,113) {42};
\node[anchor=east] at(29,94) {123};
\node[anchor=east] at(29,75) {777};
\node[anchor=east] at(29,56) {1001};
\node[anchor=east] at(29,37) {1002};
\node[font=\small\bfseries] at(103.50,139) {Prefix KL (nats per token)};
\draw[grayline!45] (43.00,27) -- (43.00,124);
\node[font=\footnotesize] at(43.00,18) {0.03};
\draw[grayline!45] (73.25,27) -- (73.25,124);
\node[font=\footnotesize] at(73.25,18) {0.05};
\draw[grayline!45] (103.50,27) -- (103.50,124);
\node[font=\footnotesize] at(103.50,18) {0.07};
\draw[grayline!45] (133.75,27) -- (133.75,124);
\node[font=\footnotesize] at(133.75,18) {0.09};
\draw[grayline!45] (164.00,27) -- (164.00,124);
\node[font=\footnotesize] at(164.00,18) {0.11};
\draw[grayline,thick] (70.48,113)--(136.58,113);
\draw[black,line width=0.9pt,fill=white] (70.48,113) circle(2.7);
\fill[deep] (136.58,113) circle(2.7);
\fill[warm] (70.92,116) rectangle ++(4,4);
\draw[grayline,thick] (87.50,94)--(148.19,94);
\draw[black,line width=0.9pt,fill=white] (87.50,94) circle(2.7);
\fill[deep] (148.19,94) circle(2.7);
\fill[warm] (100.42,97) rectangle ++(4,4);
\draw[grayline,thick] (83.58,75)--(120.55,75);
\draw[black,line width=0.9pt,fill=white] (83.58,75) circle(2.7);
\fill[deep] (120.55,75) circle(2.7);
\fill[warm] (60.86,78) rectangle ++(4,4);
\draw[grayline,thick] (105.75,56)--(147.66,56);
\draw[black,line width=0.9pt,fill=white] (105.75,56) circle(2.7);
\fill[deep] (147.66,56) circle(2.7);
\fill[warm] (132.81,59) rectangle ++(4,4);
\draw[grayline,thick] (44.64,37)--(108.30,37);
\draw[black,line width=0.9pt,fill=white] (44.64,37) circle(2.7);
\fill[deep] (108.30,37) circle(2.7);
\fill[warm] (129.36,40) rectangle ++(4,4);
\node[font=\small\bfseries] at(254.50,139) {Greedy accuracy (\%)};
\draw[grayline!45] (194.00,27) -- (194.00,124);
\node[font=\footnotesize] at(194.00,18) {40};
\draw[grayline!45] (224.25,27) -- (224.25,124);
\node[font=\footnotesize] at(224.25,18) {46};
\draw[grayline!45] (254.50,27) -- (254.50,124);
\node[font=\footnotesize] at(254.50,18) {52};
\draw[grayline!45] (284.75,27) -- (284.75,124);
\node[font=\footnotesize] at(284.75,18) {58};
\draw[grayline!45] (315.00,27) -- (315.00,124);
\node[font=\footnotesize] at(315.00,18) {64};
\draw[grayline,thick] (267.61,113)--(286.77,113);
\draw[black,line width=0.9pt,fill=white] (267.61,113) circle(2.7);
\fill[deep] (286.77,113) circle(2.7);
\fill[warm] (274.68,116) rectangle ++(4,4);
\draw[grayline,thick] (249.46,94)--(293.82,94);
\draw[black,line width=0.9pt,fill=white] (249.46,94) circle(2.7);
\fill[deep] (293.82,94) circle(2.7);
\fill[warm] (297.88,97) rectangle ++(4,4);
\draw[grayline,thick] (273.66,75)--(263.58,75);
\draw[black,line width=0.9pt,fill=white] (273.66,75) circle(2.7);
\fill[deep] (263.58,75) circle(2.7);
\fill[warm] (291.82,78) rectangle ++(4,4);
\draw[grayline,thick] (202.07,56)--(270.63,56);
\draw[black,line width=0.9pt,fill=white] (202.07,56) circle(2.7);
\fill[deep] (270.63,56) circle(2.7);
\fill[warm] (300.90,59) rectangle ++(4,4);
\draw[grayline,thick] (274.67,37)--(254.50,37);
\draw[black,line width=0.9pt,fill=white] (274.67,37) circle(2.7);
\fill[deep] (254.50,37) circle(2.7);
\fill[warm] (305.94,40) rectangle ++(4,4);
\node[font=\small\bfseries] at(405.50,139) {Sampled accuracy (\%)};
\draw[grayline!45] (345.00,27) -- (345.00,124);
\node[font=\footnotesize] at(345.00,18) {40};
\draw[grayline!45] (375.25,27) -- (375.25,124);
\node[font=\footnotesize] at(375.25,18) {46};
\draw[grayline!45] (405.50,27) -- (405.50,124);
\node[font=\footnotesize] at(405.50,18) {52};
\draw[grayline!45] (435.75,27) -- (435.75,124);
\node[font=\footnotesize] at(435.75,18) {58};
\draw[grayline!45] (466.00,27) -- (466.00,124);
\node[font=\footnotesize] at(466.00,18) {64};
\draw[grayline,thick] (423.65,113)--(426.68,113);
\draw[black,line width=0.9pt,fill=white] (423.65,113) circle(2.7);
\fill[deep] (426.68,113) circle(2.7);
\fill[warm] (411.57,116) rectangle ++(4,4);
\draw[grayline,thick] (391.38,94)--(432.72,94);
\draw[black,line width=0.9pt,fill=white] (391.38,94) circle(2.7);
\fill[deep] (432.72,94) circle(2.7);
\fill[warm] (408.54,97) rectangle ++(4,4);
\draw[grayline,thick] (414.58,75)--(383.32,75);
\draw[black,line width=0.9pt,fill=white] (414.58,75) circle(2.7);
\fill[deep] (383.32,75) circle(2.7);
\fill[warm] (415.60,78) rectangle ++(4,4);
\draw[grayline,thick] (373.23,56)--(397.43,56);
\draw[black,line width=0.9pt,fill=white] (373.23,56) circle(2.7);
\fill[deep] (397.43,56) circle(2.7);
\fill[warm] (419.63,59) rectangle ++(4,4);
\draw[grayline,thick] (402.48,37)--(380.29,37);
\draw[black,line width=0.9pt,fill=white] (402.48,37) circle(2.7);
\fill[deep] (380.29,37) circle(2.7);
\fill[warm] (423.67,40) rectangle ++(4,4);
\draw[black,line width=.9pt,fill=white] (90,0) circle(2.7);
\node[anchor=west] at(95,0) {Centered};
\fill[deep] (184,0) circle(2.7);
\node[anchor=west] at(189,0) {Centered with $K_v$};
\fill[warm] (314,-2) rectangle ++(4,4);
\node[anchor=west] at(321,0) {Independent};
\end{tikzpicture}
\caption{\textbf{Movement and accuracy in the same five runs per arm.} Prefix movement is Kullback--Leibler (KL) divergence from the base model. Lines compare centering with and without $K_v$ on $(6,2)$ at step 30. Squares show independent sampling with the same seed. The prefix moves farther in every pair; the accuracy changes differ in sign.}
\label{fig:seeds}
\end{figure*}
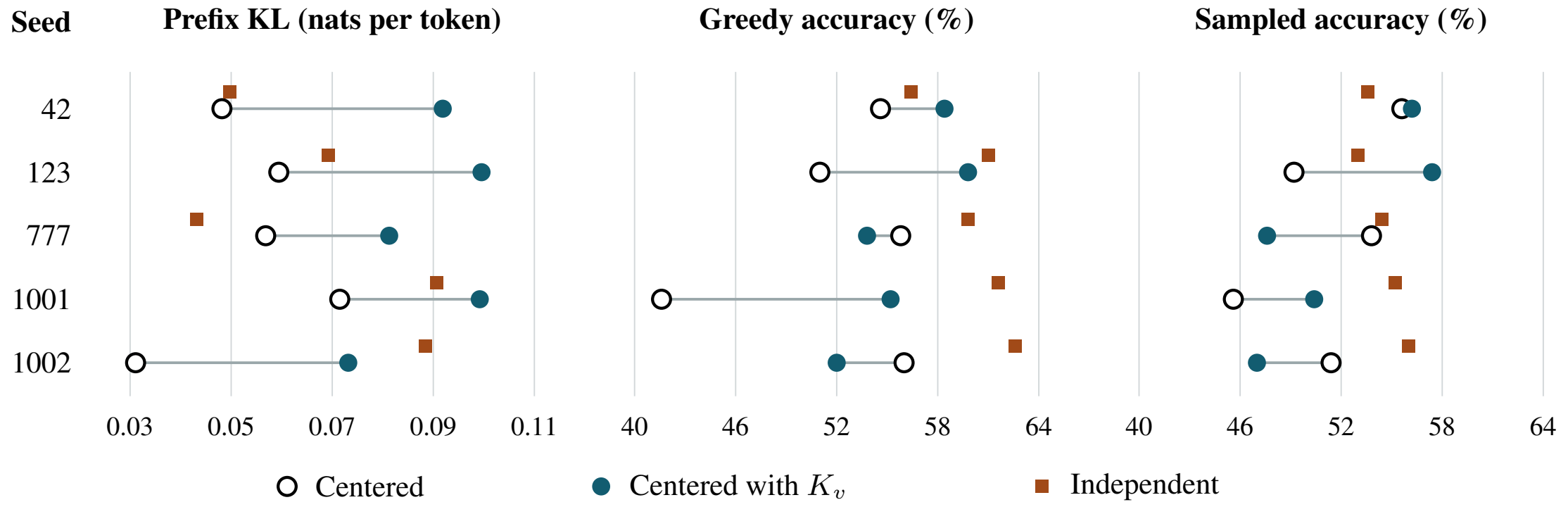

Table~\ref{tab:train} reports the four arms at the common endpoint. Figure~\ref{fig:seeds} separates the five matched comparisons. The controller shortened 13 of 600 proposed batch steps across the four arms.

\begin{table}[ht]
\centering
\caption{\textbf{Qwen3-8B-Base after 30 steps.} Mean KL in nats per valid token and accuracy in percent. Each row averages the same five seeds. Multipliers apply to the prefix only.}
\label{tab:train}
\small
\setlength{\tabcolsep}{3.2pt}
\begin{tabular}{@{}lrrrr@{}}
\toprule
& \multicolumn{2}{c}{KL} & \multicolumn{2}{c}{Accuracy}\\
\cmidrule(lr){2-3}\cmidrule(l){4-5}
Rule & Prefix & Suffix & Greedy & Sampled\\
\midrule
Independent & .0683 & .0633 & 60.28 & 54.44\\
Centered & .0534 & .0697 & 51.80 & 51.12\\
Centered $K_v$ & .0890 & .0661 & 55.84 & 51.72\\
Standardized $1/r$ & .1528 & .1427 & 56.72 & 53.88\\
\bottomrule
\end{tabular}
\end{table}

\sech{Displacement.} All five pairs in Figure~\ref{fig:seeds} show a larger prefix change with $K_v$ than with raw centering. The mean rises by $0.0356$ nats per token $[0.0286,0.0423]$. This takes the corrected mean to $0.0890$, past the independent mean of $0.0683$. The corresponding suffix change is $-0.0036$ $[-0.0258,0.0176]$. Intervals are pointwise 95\% percentiles conditional on the problems. With only five pairs, these intervals are descriptive; repeated resampling creates no additional independent runs.

\sech{Accuracy.}
Seeds 777 and 1002 lose accuracy with $K_v$ under both decoding rules. The mean greedy change is $+4.04$ percentage points $[-1.64,9.72]$ and the sampled change is $+0.60$ points $[-4.12,5.32]$. Independent sampling has the highest mean in both accuracy columns of Table~\ref{tab:train}.

\subsection{Credit and displacement}

$K_v$ increases the weight on prefix credit. At step 30 we observed larger prefix KL in every pair. That need not happen at the first step. For seed 123, both centered arms started with the same 16,490 valid tokens and rewards. The controller accepted both proposals in full. Yet after this batch, prefix KL was $0.015130$ for raw centering and only $0.012633$ with $K_v$.

Theorem~\ref{th:center} concerns an expected update before optimization. Even on one batch, the optimizer combines prefix and suffix contributions to shared parameters. Clipping and the second pass through the batch also intervene before we measure divergence. Multiplying a credit by $7/2$ need not multiply a distance by $7/2$.

\subsection{At the first divergence target}

We can compare the same runs at a different stopping point. Use the first checkpoint within $0.002$ of a total KL of $0.05$ nats per valid token. The target averages over the whole answer. The prefix and suffix divergences need not match separately.

Both centered arms reached this target in all five seeds. The corrected arm took 7.8 steps on average, compared with 13.0 for raw centering. The order varies. For seed 123 the corrected arm took nine steps and raw took four. For seed 777 the corrected arm took eleven steps and raw took 24.

At the first hit, sampled accuracy with $K_v$ was lower by $3.36$ percentage points on average (difference $-3.36$ $[-5.96,-0.76]$). In Figure~\ref{fig:seeds} seed order, the five differences at this earlier checkpoint were $0$, $-4.2$, $+0.2$, $-5.0$ and $-7.8$ points. The first-hit comparison allows different numbers of batches. At step 30 we instead match the number of batches, but the two mean total divergences differ: $0.0754$ with $K_v$ and $0.0630$ without it.

\sech{How much can five pairs resolve?}
The bootstrap interval at the first target excludes zero. As a sensitivity check, assume that under the null we can independently flip the signs of the paired differences. Of the $2^5=32$ possible sign assignments, eight give an absolute mean at least as large as the one observed for sampled accuracy at the first target. Even five positive changes in prefix KL at step 30 give a two-sided probability of $2/32$. These two-sided probabilities are $0.25$ and $0.0625$, respectively. At step 30 the values for suffix KL, greedy accuracy and sampled accuracy are $0.625$, $0.375$ and $0.8125$. Neither the intervals nor the sign checks adjust for multiple comparisons. We take these differences as descriptions of the five pairs. They establish neither an accuracy gain nor convergence.

\section{Choosing and checking a credit rule}\label{sec:practice}
Two choices determine which calculation applies: which samples form the group, and which quantity the update should estimate. Table~\ref{tab:rules} summarizes the targets for a fixed tree.

\begin{table}[ht]
\centering
\caption{\textbf{Choose the target before the credit.} For a single fork, $r$ is the fraction in \eqref{eq:pooled}. For each comparison that uses a multiplier, assume at least two starts.}
\label{tab:rules}
\small
\begin{tabular}{@{}>{\raggedright\arraybackslash}p{.39\linewidth}>{\raggedright\arraybackslash}p{.55\linewidth}@{}}
\toprule
Credit & What the average update does\\
\midrule
Center & Retains fraction $r$ on the prefix and $1$ on each ending.\\[4pt]
Center with $K_v$ & Follows $b\nabla J$ at every depth.\\[4pt]
Standardize, then scale by $K_v$ or $1/r$ & No general Euclidean gradient for shared binary groups of four or more.\\[4pt]
Count on shared draws & Follows $\nabla\E[L(S)/G]$ even on a common stem.\\
\bottomrule
\end{tabular}
\end{table}

\sech{If expected reward is the target,} start with the centered rule. Log which sampled actions each answer used. For each draw record two numbers: the descendant count $n_v$ and the sum $T_v$ of their rewards. Compare credits \emph{before} clipping or dividing by $G$:
\[
 K_v(T_v-n_v\bar R)
 \quad\text{and}\quad
 b\left(T_v-n_v\frac{G\bar R-T_v}{G-n_v}\right).
\]
They should agree to rounding error whenever there is at least one outside leaf. For example, suppose the six-leaf start produces four successes and the other start produces none. The group mean is $1/2$. On the first start the raw sum is $4-6/2=1$ and the corrected sum is $7/2$. The outside calculation gives exactly $(7/8)(4-0)=7/2$. Using the mean instead of the sum would miss a factor of six. This check uses only rewards and draw identities; it needs neither policy gradients nor repeated sampling. It also applies to every shared draw below the first fork.

\sech{If standardized endings are essential,} choose whether an explicit objective is required. The count construction provides one. It values a block of successes differently from the same number of independent successes in expectation. Multiplying standardized prefix credit instead is easy, but the resulting update has no general gradient guarantee. Neither choice comes with a variance guarantee.

\subsection{Which tree methods does the calculation cover?}
A rollout method chooses which actions to sample, how to weight each path and which rewards to compare. Only the last two choices can be checked from the credit arithmetic after generation.

\sech{Sampling.}
Choosing where to branch using uncertainty about gradients \citep{khomich2026epigtree} or a change in belief \citep{lei2026fork}, selecting examples by gradient alignment \citep{yang2026gradalign}, and taking auxiliary continuations to estimate values \citep{kazemnejad2024vineppo} need their own checks on which paths enter the loss. A hindsight intervention that attaches new branches to selected answers \citep{zhao2026trigrpo} can change the law of the retained paths. It is not the fixed sampling experiment of Theorem~\ref{th:center}. Shared denoising trajectories \citep{ding2025diffusiontreegrpo} likewise require identifying the random draws and scores before applying a counting argument.

\sech{Weighting.}
Reindexing the same path loss by frequency is an identity. Reweighting a nonterminal decision by the inverse square root of its descendant count, as in the credit design of \citet{hou2025treerl}, changes that loss. It need not compensate for baseline subtraction. In a pairwise account of group updates \citep{zhou2026ustatistic}, correcting the probability that a pair is included \citep{nomand2026pair} differs from accounting for dependence when every planned pair is present.

\sech{Comparison groups.}
Building a tree from matching tokens in completed responses \citep{tran2025tempo} need not imply shared sampling. A softmax transformation of advantages \citep{hernandez2026softmaxgrpo} changes how peers interact. Analyses of the local curvature of normalized updates \citep{ge2026curvature} concern the scale and direction of a step. Our question is different: does the expected field integrate to a scalar across policies?

\subsection{Limits and open comparisons}

We held the tree fixed before sampling. Keeping only promising branches, changing path weights with answer length or sampling children without replacement can invalidate the comparison. The theory concerns the first on-policy update. Clipping, repeated use of the same batch and adaptive optimization all separate training from this idealization.

\sech{What would separate movement from benefit?}
The asymmetric split makes a useful control possible. The node factors correct each start, while $7/3$ corrects only the average. Comparing these two centered rules in training would hold the expected prefix update fixed at a common policy while changing its variability. The training arms here do not isolate that difference. In particular, the pooled arm also standardizes the rewards. The budget matters, too. In these five pairs the sampled accuracy difference changes sign between step 30 and the first divergence target. Neither comparison predicts the sign under a new budget.

\section{Conclusion}

One early draw can change several answers and the baseline used to judge them. For centered credit, counting those answers tells us exactly how much signal remains and how to recover it. For standardized credit, the same count cannot in general restore a gradient. Working backwards from the required unshared credit instead identifies a joint objective. The experiments distinguish two ways of counting starts and show that credit affects policy movement. Whether the resulting policy solves more problems remains open.

\section*{Impact Statement}
When a training system reuses an early decision, a reward computed at the end of each answer may give that decision less weight than intended. The correction studied here can also amplify a noisy or mistaken grade. Our evaluation concerns mathematical problems, for which an automatic grader can reject equivalent expressions. A larger change in the policy is not evidence of safer or more reliable reasoning. No trained model is released with this work.

\end{document}